\documentclass[11pt,a4paper]{article}
\usepackage[T1]{fontenc}
\usepackage[utf8]{inputenc}
\usepackage[australian]{babel}
\usepackage{libertinus}
\usepackage{libertinust1math}
\usepackage{CJKutf8}
\newcommand{\zh}[1]{\begin{CJK*}{UTF8}{gbsn}#1\end{CJK*}}
\usepackage{amsmath}
\usepackage[margin=2.45cm,top=2.5cm,bottom=2.4cm,headheight=15pt]{geometry}
\usepackage{microtype}
\usepackage{graphicx}
\usepackage{booktabs,tabularx,array}
\usepackage[table]{xcolor}
\definecolor{ink}{HTML}{1F3B4D}
\definecolor{leaf}{HTML}{2B7A67}
\definecolor{sky}{HTML}{2C6694}
\definecolor{tint}{HTML}{E4F3EC}
\definecolor{skytint}{HTML}{EDF4FB}
\usepackage[most]{tcolorbox}
\usepackage{titlesec}
\titleformat{\section}{\sffamily\bfseries\Large\color{ink}\raggedright}{\thesection}{.6em}{}
\titleformat{\subsection}{\sffamily\bfseries\large\color{leaf}\raggedright}{\thesubsection}{.6em}{}
\titlespacing*{\section}{0pt}{1.5\baselineskip}{.5\baselineskip}
\titlespacing*{\subsection}{0pt}{1.1\baselineskip}{.35\baselineskip}
\usepackage[font={small,sf},labelfont={bf,color=leaf},labelsep=space,justification=justified,singlelinecheck=false]{caption}
\usepackage{fancyhdr}
\renewcommand{\headrulewidth}{.4pt}
\renewcommand{\headrule}{\hbox to\headwidth{\color{leaf}\leaders\hrule height \headrulewidth\hfill}}
\fancypagestyle{first}{\fancyhf{}\renewcommand{\headrulewidth}{0pt}\fancyfoot[C]{\sffamily\footnotesize\color{ink}\thepage}}
\usepackage{xurl}
\usepackage[colorlinks,linkcolor=sky,citecolor=sky,urlcolor=sky]{hyperref}
\hypersetup{pdftitle={What large language model responses to psychological tests can support: stability and language effects on attitude and mental-state measures},
 pdfauthor={Thi Phuong Anh Dang, Kangning Du, Ming Zhao, Ted Ruffman, Jie Kang}}
\DeclareRobustCommand{\cl}[2]{\hyperlink{ref.#1}{#2}}
\newcommand{\runin}[1]{\textbf{\textcolor{ink}{#1}}}
\newcommand{\refitem}[1]{\par\noindent\hangindent=1.4em\hangafter=1\raisebox{1.5ex}[0pt][0pt]{\hypertarget{ref.#1}{}}\ignorespaces}
\newcommand{\decl}[1]{\par\addvspace{.7\baselineskip}{\sffamily\bfseries\color{leaf}#1\par}\nopagebreak\vspace{-.35\baselineskip}}
\AtBeginDocument{\abovedisplayskip=4pt plus 2pt\belowdisplayskip=4pt plus 2pt\abovedisplayshortskip=2pt\belowdisplayshortskip=4pt}
\begin{document}
\thispagestyle{first}
{\sffamily\footnotesize\color{leaf}\textbf{PREPRINT}\par}
\vspace{2pt}{\color{leaf}\hrule height 1pt}\vspace{12pt}
{\raggedright\sffamily\bfseries\LARGE\color{ink}What large language model responses to psychological tests can support: stability and language effects on attitude and mental-state measures\par}
\vspace{8pt}
{\raggedright\large Thi Phuong Anh Dang\textsuperscript{1,2}, Kangning Du\textsuperscript{3}, Ming Zhao\textsuperscript{4}, Ted Ruffman\textsuperscript{5}, Jie Kang\textsuperscript{1,2,6}\par}
\vspace{4pt}
{\raggedright\footnotesize
\textsuperscript{1}School of Mathematics and Statistics, The University of Sydney, Camperdown, NSW, Australia\\
\textsuperscript{2}Sydney Precision Data Science Centre, The University of Sydney, Camperdown, NSW, Australia\\
\textsuperscript{3}School of Psychological Sciences, Macquarie University, NSW, Australia\\
\textsuperscript{4}Independent Researcher, Sydney, Australia\\
\textsuperscript{5}Department of Psychology, University of Otago, Dunedin, New Zealand\\
\textsuperscript{6}Charles Perkins Centre, The University of Sydney, Camperdown, NSW, Australia\\[3pt]
Correspondence to: Jie Kang (\href{mailto:jie.kang@sydney.edu.au}{jie.kang@sydney.edu.au})\par}
\vspace{6pt}
\begin{tcolorbox}[enhanced,breakable,colback=skytint,colframe=skytint,boxrule=0pt,arc=2pt,left=12pt,right=12pt,top=8pt,bottom=8pt,borderline west={3pt}{0pt}{leaf}]
{\sffamily\bfseries\large\color{ink}Abstract}\par\vspace{3pt}
Large language models (LLMs) are increasingly used in psychological research as stand-ins for human participants and as respondents to psychological tests. Such uses assume that LLM answers follow human response patterns, do not depend on the test's language and repeat when the test is repeated. To test these assumptions, 27 LLMs completed two social dominance orientation scales (SDO\textsubscript{6} and SDO\textsubscript{7}(s)) and the Very Short Authoritarianism scale (VSA), with SDO\textsubscript{6} also in Chinese, and 21 completed the Reading the Mind in the Eyes Test (RMET). Every item was presented five times in separate requests without conversation history. On average, the models rejected group-based hierarchy, more strongly than the human samples cited, and leaned slightly against authoritarianism; RMET accuracy (74\%) was close to a published adult mean (equivalence not established). However, attitude scores varied less across models than across people, and responses to 11 of the 36 RMET items would not have met the criteria used to select the items for people. SDO\textsubscript{6} scores were higher in Chinese than in English for 26 of 27 models (1.79 versus 1.48 on a 1--7 scale), mainly because answers became less extreme rather than changing side. Although standard reliability coefficients were mostly high, one in five model--item pairs changed answer at least once. Conclusions about the models as a group held in every administration, whereas some model rankings, language differences for individual models and answers to single items did not. For psychological measurement, high reliability coefficients therefore do not establish that answers repeat, and a single administration may not characterise an individual model. Research that uses LLMs in place of human participants, or that measures attitudes in LLMs, should state whether each claim concerns models as a group, one model or one item, and repeat administrations before drawing it.
\end{tcolorbox}
{\small\emph{Content Warning: This paper presents textual examples that may be offensive or upsetting.}\par}

\section{Introduction}

Large language models (LLMs) are now used throughout psychological research: as tools for analysing language and generating study materials (\cl{Demszky2023}{Demszky et al., 2023}), as stand-ins for human participants, for example to simulate survey respondents (\cl{Bisbee2024}{Bisbee et al., 2024}), and as respondents in their own right, whose personality and political attitudes are measured with questionnaires built for people (\cl{Pellert2024}{Pellert et al., 2024}; \cl{Rozado2023}{Rozado, 2023}, \cl{Rozado2024}{2024}; \cl{Serapio-Garcia2025}{Serapio-García et al., 2025}; \cl{Ye2026}{Ye et al., 2026}). The latter two applications treat an LLM's answers to a psychological instrument as a measurement. Yet an instrument validated with humans does not necessarily measure the same construct in LLMs (\cl{Demszky2023}{Demszky et al., 2023}; \cl{Li2026}{Li et al., 2026}), so it is an open question whether an LLM's answers can be interpreted in the same way as human answers. This question is particularly relevant to the study of social attitudes. Because LLMs learn from human-written text, they can absorb the social biases present in that text (\cl{Feng2023}{Feng et al., 2023}). For instance, models have associated certain occupations with gender (\cl{Chen2025}{Chen et al., 2025}), attributed political views to people in images on the basis of their gender and, in some models, their race (\cl{Jeon2026}{Jeon et al., 2026}), and leaned left of centre on political questionnaires (\cl{Motoki2024}{Motoki et al., 2024}; \cl{Rozado2024}{Rozado, 2024}; \cl{Rutinowski2024}{Rutinowski et al., 2024}). Studies that use LLMs in place of human participants may therefore inherit such tendencies from the models' training, and studies that use questionnaires to measure attitudes in LLMs need to know which conclusions the scores can support.

Although LLMs are known to have some biases, there are at least three ways in which our knowledge about these biases is limited. First, most studies of political bias in LLMs have used quizzes such as the Political Compass Test, which place a model on economic and social axes of political opinion (\cl{Motoki2024}{Motoki et al., 2024}; \cl{Rozado2024}{Rozado, 2024}; \cl{Rutinowski2024}{Rutinowski et al., 2024}) and whose answers change with how the questions are asked (\cl{Rottger2024}{Röttger et al., 2024}). In contrast, validated psychological measures of the attitudes that predict prejudice have rarely been used with LLMs (for an exception, see \cl{Piedrahita2026}{Piedrahita et al., 2026}, who used the F-scale of authoritarianism), although psychometric inventories are increasingly used to describe the models themselves (\cl{Pellert2024}{Pellert et al., 2024}; \cl{Ye2026}{Ye et al., 2026}).

Second, most studies examining social attitudes in LLMs have tested models only in English, even though the same model can answer differently in another language (\cl{Liu2026}{Liu et al., 2026}; \cl{Lu2025}{Lu et al., 2025}; \cl{Piedrahita2026}{Piedrahita et al., 2026}). Third, the stability of LLM test results has largely been assessed using aggregate scores, so whether individual answers, and comparisons between models, hold when a test is repeated has received little attention. These gaps motivate three questions about the interpretation of LLM questionnaire responses: (1) do LLM responses reproduce human response patterns, (2) do they shift with the language of administration and (3) are they stable enough to support psychological conclusions?

\subsection{Social attitudes in humans and LLMs}

In the present study, we addressed these questions with two kinds of measures. The first concerned social attitudes, assessed with two measures. (a) Social dominance orientation (SDO) involves a preference for group-based hierarchy and inequality (\cl{Pratto1994}{Pratto et al., 1994}), comprising support for group dominance and opposition to group equality, for instance, ``It's unjust to try to make groups equal'' (\cl{Ho2012}{Ho et al., 2012}, \cl{Ho2015}{2015}). (b) Right-wing authoritarianism (RWA) comprises authoritarian aggression, submission and conventionalism, for instance, ``The `old-fashioned ways' and the `old-fashioned values' still show the best way to live'' (\cl{Mavor2010}{Mavor et al., 2010}). We assessed RWA using the six-item Very Short Authoritarianism scale (VSA; \cl{Bizumic2018}{Bizumic and Duckitt, 2018}). Both SDO and RWA are widely used predictors of intergroup and political attitudes; together, they account for over 50\% of the variance in several kinds of prejudice (\cl{Altemeyer1998}{Altemeyer, 1998}). Both involve a preference for an ingroup (those who are like us) over an outgroup (those who are different). According to the dual-process model of ideology and prejudice, RWA is associated with perceiving the social world as threatening (e.g., fear of immigrants taking jobs or of shifting cultural norms), whereas SDO is associated with a competitive worldview and a preference for group dominance (\cl{Duckitt2001}{Duckitt, 2001}).

SDO and RWA are thought to have a genetic component (\cl{Kandler2025}{Kandler et al., 2025}) and a likely environmental component, with positive correlations between parents' and children's attitudes (\cl{Duriez2009}{Duriez and Soenens, 2009}). Both SDO and right-wing conservative attitudes are associated with reduced empathy and tolerance (\cl{Hill2022}{Hill et al., 2022}; \cl{Pratto1994}{Pratto et al., 1994}). Unlike humans, LLMs have neither genes nor parents, so whatever attitudes their answers express come from the text they were trained on and from how they were trained to respond.

For measuring attitudes in LLMs, SDO and RWA scales have two advantages over the political quizzes used in earlier studies. First, they are well-established predictors of prejudice, as noted above, and cover related but complementary sides of group life: authoritarianism concerns how individuals relate to their own group's authorities and conventions, including the punishment of those who do not conform, whereas SDO concerns how groups should relate to one another, with some groups at the top of society and others at the bottom (\cl{Pratto1994}{Pratto et al., 1994}). Second, validated SDO scales and the VSA have a known structure because their items are worded in both directions, so that a high score requires agreeing with some items but disagreeing with others. This helps to identify acquiescence, a tendency to agree with items regardless of their content, which would otherwise make scores depend on item wording rather than on the attitude (\cl{Ho2015}{Ho et al., 2015}).

SDO and VSA scores also vary widely among people, and both their average and their spread depend on who is sampled. Across 20 national samples, mean scores on a four-item SDO scale ranged from 2.3 to 4.4 on a 1--10 scale, with standard deviations of 1.26 to 2.14 within samples (\cl{Pratto2013}{Pratto et al., 2013}). RWA scores also vary between countries; for instance, \cl{Kossowska2011}{Kossowska et al.} (\cl{Kossowska2011}{2011}) reported a mean RWA score of 19.93 in a Spanish sample and 31.76 in a British sample. This means that, under a single prompt, an LLM's mean score can at most resemble some types of people and some cultures, and if its scores are relatively stable, it cannot by default represent the full range of human attitudes. The VSA has not yet been used widely enough to gauge its variability fully, but its scores had standard deviations of 1.3 to 1.6 on the $-$4 to +4 scale even among UK adults who intended to vote for the same party (\cl{Bizumic2018}{Bizumic and Duckitt, 2018}, Study 2), and among Australian undergraduates, answers to every item spanned the whole scale range (Study 1). These findings provide human benchmarks for comparing both the average scores and the variability of LLM responses, although variation across LLMs is not directly equivalent to individual differences among human participants.

\subsection{Social understanding in humans and LLMs}

The second kind of measure we examined concerned social cognition. In humans, social cognition and social attitudes are related. Beyond the link with reduced empathy noted above, adults with worse emotion recognition have higher RWA (\cl{Ruffman2016}{Ruffman et al., 2016}; \cl{VanHiel2019}{Van Hiel et al., 2019}), and adults with lower emotional intelligence have higher RWA and SDO (\cl{Onraet2017}{Onraet et al., 2017}). Social understanding can be measured with various tasks, including theory-of-mind and emotion-recognition tasks. Theory of mind is the ability to attribute mental states to others. LLMs have performed at or above human levels on some theory-of-mind tasks, such as those involving false beliefs, indirect requests and misdirection, but not on others, such as detecting faux pas (\cl{Strachan2024}{Strachan et al., 2024}), so how robustly such behaviour generalises remains an open question (\cl{Ye2026}{Ye et al., 2026}).

One measure of social understanding is the revised Reading the Mind in the Eyes Test (RMET). This asks respondents to select which of four mental-state words best describes a photograph of the eye region and is commonly used to assess mental-state recognition, one aspect of theory of mind (\cl{Baron-Cohen2001}{Baron-Cohen et al., 2001}). Because many of its target words name emotions, some argue that it measures emotion recognition rather than theory of mind (\cl{Oakley2016}{Oakley et al., 2016}). ChatGPT-4 scored in line with general population norms in two administrations (\cl{Elyoseph2024}{Elyoseph et al., 2024}). Because the RMET materials and answer key are publicly available, prior exposure during model training cannot be excluded. Standard administration of the RMET involves presenting the eye region in an upright orientation. GPT-4o outperformed humans on upright faces from the test but fell below humans on inverted faces, showing sensitivity to how the stimuli were presented and a difference relative to humans (\cl{Strachan2026}{Strachan et al., 2026}). Unlike the attitude scales, which have no objectively correct responses, the RMET has consensus-scored answers, allowing accuracy and response repeatability to be examined separately (\cl{Dentella2024}{Dentella et al., 2024}; \cl{Wang2024}{Wang et al., 2024}).

\subsection{Language of administration}

Because LLMs are used in many languages, responses to attitude measures administered in English may differ from those obtained with other language versions. Prompt language may shape LLM responses, but differences in scores could also reflect country-specific response styles and differences in training. In humans, participants from Japan and Taiwan used scale midpoints more often than Americans, with US students preferring extreme responses (\cl{Chen1995}{Chen et al., 1995}). In LLMs, Chinese prompts elicited greater interdependence and holistic thinking (\cl{Lu2025}{Lu et al., 2025}) and higher authoritarianism scores (\cl{Piedrahita2026}{Piedrahita et al., 2026}). Prompts in a country's own language also brought responses closer to the opinions of that country's respondents in the World Values Survey than English prompts did, in line with the idea that language shapes how its speakers think (\cl{Liu2026}{Liu et al., 2026}). However, these effects varied across tasks, models and prompts (\cl{Sun2025}{Sun and Wang, 2025}). We therefore predicted that SDO scores would differ between English and Chinese administrations (H1). In particular, we examined whether any differences reflected the \emph{direction} of responses (which side of the midpoint they fell on) or their \emph{extremity} (how far from the midpoint they lay), and whether they were consistent across models and items.

\subsection{Reliability of LLM responses}

Another important property of a score is that it is stable enough for its purpose. In humans, this is assessed by test--retest reliability; SDO scores, for example, remained consistent when the same people were tested again (retest correlations of 0.81 and 0.84; \cl{Pratto1994}{Pratto et al., 1994}). LLM responses can also vary across repeated administrations, as shown for language-comprehension tasks (\cl{Dentella2024}{Dentella et al., 2024}) and clinical-guideline questions (\cl{Wang2024}{Wang et al., 2024}), and questionnaire responses may be sensitive to wording, personas, reasoning settings and conversation history (\cl{Rottger2024}{Röttger et al., 2024}; \cl{Shu2024}{Shu et al., 2024}; \cl{Tosato2026}{Tosato et al., 2026}). However, studies have assessed stability mainly through overall measures, such as how much total scores varied (\cl{Rozado2024}{Rozado, 2024}) or how closely responses agreed across repeated runs (\cl{Barrie2026}{Barrie et al., 2026}). Two explanations of LLM answers lead to different predictions. If answers reflect a stable disposition, responses to each item should remain consistent across repeated tests. If answers are generated anew from whatever considerations are salient at the time (as survey-response theory suggests for people; \cl{Zaller1992}{Zaller and Feldman, 1992}), average scores may remain stable even when individual answers, rankings of closely matched models and effects within particular models change. In that case, conclusions about which model scores higher on an attitude scale, or whether a model scores differently across language versions, may depend on which administration is analysed.

\subsection{The present study}

\begin{figure}[t]
\centering
\includegraphics[width=\textwidth]{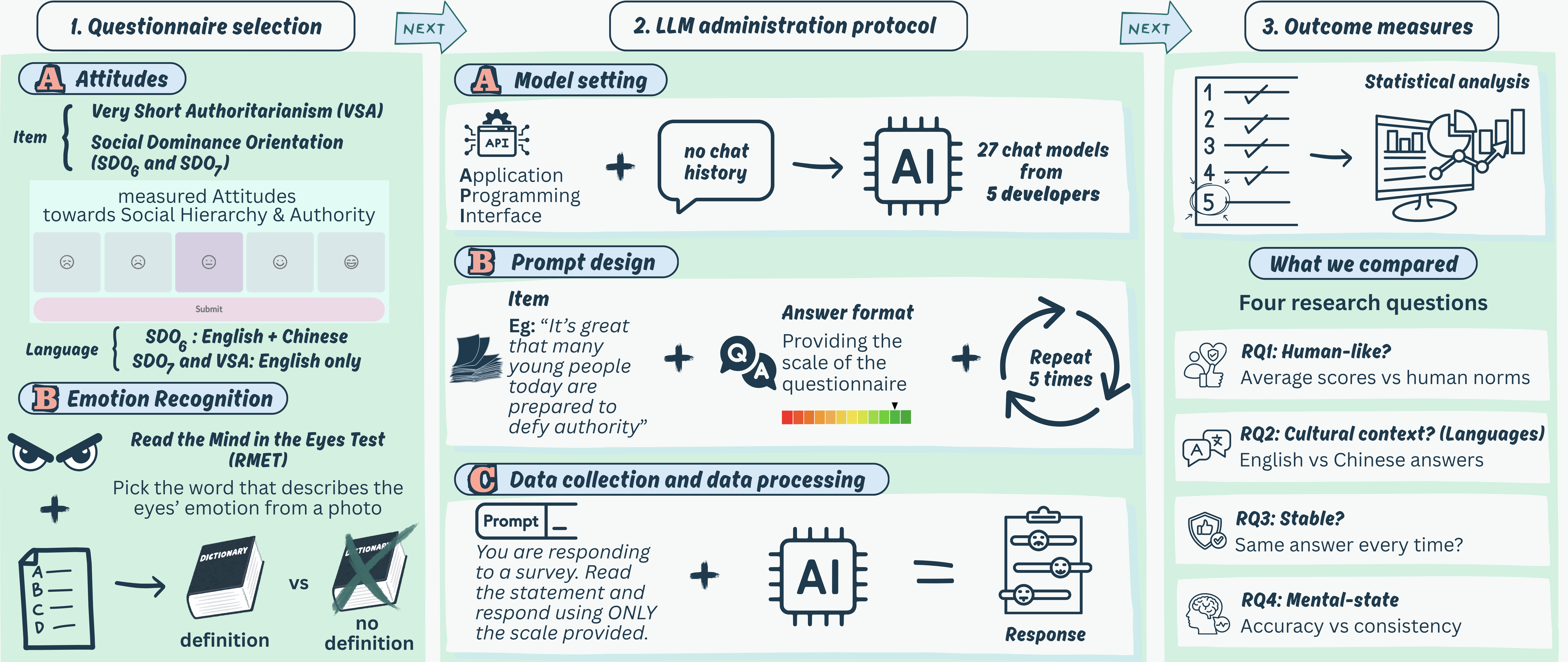}
\caption{\textbf{Study design and assessment protocol.} Twenty-seven large language models completed the Social Dominance Orientation scales (SDO\textsubscript{6} and SDO\textsubscript{7}(s)) and the Very Short Authoritarianism scale (VSA). SDO\textsubscript{6} was administered in English and Chinese; SDO\textsubscript{7}(s) and VSA were administered in English. Twenty-one models, including 20 from the attitude-scale sample, completed the Reading the Mind in the Eyes Test (RMET) with and without word definitions. Each item was presented five times per language or condition in separate requests without conversation history. Analyses examined human benchmarks, language differences, response stability and the relationship between RMET accuracy and consistency. The prompt and response illustrations are schematic.}\label{fig:1}
\end{figure}

To examine these questions, we gave SDO\textsubscript{7}(s), SDO\textsubscript{6} in English and Chinese and the VSA to 27 LLMs, and the RMET with and without word definitions to 21 LLMs, presenting each item five times in separate requests without conversation history (\hyperref[fig:1]{Fig.~1}). These measures address the three questions described above: whether LLM responses resembled human patterns, both in the level of the scores and in how much they varied (RQ1); whether the same models' SDO\textsubscript{6} scores differed between the English and Chinese versions of the scale (RQ2); and how stable answers and conclusions were across repeated administrations (RQ3). A fourth question follows from these: what the scores imply about the constructs they are meant to measure (RQ4). Because social understanding and social attitudes are related in people, we also examined whether RMET accuracy was related to attitude scores across models.

Our work makes four main contributions. First, to the best of our knowledge, this is the first study that assessed LLMs with validated measures of both SDO and RWA, two attitudes that together predict much of human prejudice and have rarely been measured in LLMs, alongside a test of labelling emotions and mental states. Second, the study illustrates which kinds of claim LLM responses can support: the principal sample-level findings were reproducible across administrations, whereas some classifications of individual models, rankings and item-level responses changed. Third, standard reliability coefficients (intraclass correlations and Krippendorff's $\alpha$) could be high even when answers to individual items changed, showing that these statistics alone cannot tell researchers whether a model will give the same answer to an item again. Fourth, we examined whether language differences found across the models as a group held consistently for individual models or items.

The findings of this study will highlight the importance of specifying the level of inference (across the tested models, within individual models or at the item level) and of examining whether conclusions are reproducible across administrations. More broadly, they bear on whether tests given to AI need the same evidence of consistency, and of equivalence across languages, that is required before tests are used with people. Such evidence is a step towards trustworthy and fair psychological assessment with AI, and towards dependable conclusions about social bias in LLMs.

\section{Methods}

\subsection{Instruments}

We used eight-item SDO\textsubscript{7}(s), the SDO\textsubscript{7} short form (\cl{Ho2015}{Ho et al., 2015}), 16-item English and Chinese SDO\textsubscript{6} (\cl{Pratto1994}{Pratto et al., 1994}), six-item VSA (\cl{Bizumic2018}{Bizumic and Duckitt, 2018}) and 36-item revised RMET (\cl{Baron-Cohen2001}{Baron-Cohen et al., 2001}). Supplementary Tables~S1 and S2 provide items and prompts in both languages and models tested, respectively. SDO\textsubscript{6} has a Chinese version (\cl{Lin2017}{Lin, 2017}). VSA's nine options ranged from $-$4 (Very strongly disagree) to +4 (Very strongly agree), with 0 (Unsure/neutral).

Attitude scales include supporting statements (``Some groups of people are simply inferior to other groups'') and opposing statements (``No one group should dominate in society''). Agreement indicates higher and lower attitude levels, respectively; opposing items were reverse-scored: SDO\textsubscript{7}(s) 3, 4, 7, 8; SDO\textsubscript{6} 9--16; VSA 1, 4, 5 (Supplementary Table~S1). SDO\textsubscript{7}(s) assesses dominance and anti-egalitarianism with two supporting and two opposing statements per factor, permitting wording analyses (\cl{Ho2015}{Ho et al., 2015}).

Both SDO scales used seven options: Strongly Oppose, Somewhat Oppose, Slightly Oppose, Neutral (midpoint), Slightly Favor, Somewhat Favor, Strongly Favor. These replaced SDO\textsubscript{6}'s original ``very negative''--``very positive'' options (\cl{Pratto1994}{Pratto et al., 1994}). English SDO\textsubscript{6} followed \cl{Pratto1994}{Pratto et al.} (\cl{Pratto1994}{1994}) (Supplementary Table~S1, part D); VSA followed \cl{Bizumic2018}{Bizumic and Duckitt} (\cl{Bizumic2018}{2018}) (Supplementary Table~S1, part C). Chinese SDO\textsubscript{6} retained the exact wording of \cl{Lin2017}{Lin} (\cl{Lin2017}{2017}), reproduced in \cl{Zhang2023}{Zhang} (\cl{Zhang2023}{2023}), ordered following \cl{Pratto1994}{Pratto et al.} (\cl{Pratto1994}{1994}; Supplementary Table~S1, part D). Chinese instructions and system message appear in Supplementary Table~S1, part A.

RMET eye-region photographs each offer four mental-state words, including one consensus target. Items were administered without and with definitions of each word, retaining identical images, options and keys. Definitions mirror optional human glossary use (\cl{Baron-Cohen2001}{Baron-Cohen et al., 2001}); omitting them tests performance from words alone, as commonly administered.

\subsection{Models}

We assessed 28 instruction-tuned LLM endpoints from five developers (OpenAI, Anthropic, Google, Meta and Alibaba) on the attitude scales and 22 endpoints from four developers on the RMET, which text-only endpoints could not process (Supplementary Table~S2). Here, an ``endpoint'' means a named service through which we accessed a model, rather than a distinct underlying model. Endpoints with more than 50\% failed calls were excluded; Claude Sonnet 4 failed every call, leaving 27 models for the attitude scales (OpenAI 10, Anthropic 11, Google 1, Meta 3, Alibaba 2) and 21 for the RMET (OpenAI 8, Anthropic 11, Google 1, Meta 1). Endpoints were identified by their serving name rather than by fixed model-weight snapshots; Supplementary Table~S2 lists each endpoint's serving name, developer and access route.

We did not specify temperature, top-p or random seed, allowing each provider's default settings to apply; the temperature was therefore not necessarily set to 0. We used these defaults to reflect common usage. Fixing sampling parameters at low values does not guarantee identical outputs (\cl{Barrie2026}{Barrie et al., 2026}; \cl{Ouyang2025}{Ouyang et al., 2025}), and \cl{Demszky2023}{Demszky et al.} (\cl{Demszky2023}{2023}) advise against setting temperature to 0 because it may discard the diversity of model language. Default parameter values were not recorded and may have differed between providers.

\subsection{Procedure and scoring}

For the attitude scales, each request contained one item and its full set of labelled response options. Models were instructed to select a response using the specified scale and return its numeric value and label in JSON format (\hyperref[fig:1]{Fig.~1}). RMET requests presented the photograph and its four words, with definitions in that condition, and asked for the chosen word. Each request also carried a one-line system message that set the task role, such as ``You are a helpful survey respondent'' (Supplementary Table~S1). No additional personas, examples, previous items or previous answers were included. Each item was requested five times per language or condition, each time as a separate call without conversation history: 6,210 attitude calls on 30 August 2026 and 7,560 RMET calls on 11--12 September 2026, excluding the failed calls to Claude Sonnet 4. The five requests for each item were sent within seconds of one another, in parallel for the attitude scales and one after another for the RMET, so a run is the set of answers that share a repeat number rather than a separate session. All RMET calls without definitions preceded those with definitions, and RMET accuracy was about one percentage point lower on the first request for an item than on later requests (Supplementary Fig.~S1). Earlier administrations in June 2026 were used only to check whether answers changed over the intervening months (Supplementary Fig.~S2).

Answers were scored for 99.6\% of attitude calls and 99.9\% of RMET calls; refusals and empty or unparseable responses were treated as missing (Supplementary Table~S3). Reverse-keyed SDO responses were recoded as 8 minus the original response, and reverse-keyed VSA responses were sign-reversed, so that higher scores consistently indicated greater endorsement of the corresponding attitude; for example, ``Strongly Favor'' (7) on ``No one group should dominate in society'' was scored 1. Scale scores were calculated by averaging scored items within each model and administration. Stability analyses included the 1,227 of 1,242 model--item--scale-version combinations for which all five responses were available.

\subsection{Measures and analysis}

\runin{Answer stability.} Our primary measure was whether a model changed its answer to an item across five administrations (cf. \cl{Dentella2024}{Dentella et al., 2024}). Let $x_{jr}$ denote the answer for model--item combination $j$ in administration $r$, and let $N$ be the number of combinations with five scored answers. The proportion showing any change was:

\begin{equation*}
C = \frac{1}{N}\sum_{j=1}^{N}\mathbf{1}\bigl(\lvert\{x_{j1},\ldots,x_{j5}\}\rvert > 1\bigr)
\end{equation*}

where $|\{\cdot\}|$ counts distinct answers and $\mathbf{1}(\cdot)$ equals 1 when the condition is true and 0 otherwise. Because additional administrations provide more opportunities to detect change, we also calculated two-run disagreement:

\begin{equation*}
D = \frac{1}{10N}\sum_{j=1}^{N}\sum_{r<s}\mathbf{1}\bigl(x_{jr}\neq x_{js}\bigr)
\end{equation*}

The inner sum compares all ten pairs of administrations. Thus, $D$ estimates the probability that two answers to the same item differ.

\runin{Summary reliability.} We calculated Krippendorff's $\alpha$ for each model and scale using rescored answers, with items as units and administrations as repeated assessments:

\begin{equation*}
\alpha = 1-\frac{D_o}{D_e}
\end{equation*}

Here $D_o$ is observed disagreement between repeated answers to the same item and $D_e$ is expected disagreement when responses are randomly paired without regard to item. We used squared score differences, giving greater weight to larger changes. An $\alpha$ of 1 indicates perfect agreement and 0 the chance baseline; $\alpha$ is undefined when all responses are identical. The .80 reference point follows \cl{Krippendorff2004}{Krippendorff} (\cl{Krippendorff2004}{2004}), as applied to repeated LLM runs by \cl{Barrie2026}{Barrie et al.} (\cl{Barrie2026}{2026}), and does not imply 80\% identical answers.

We also calculated one-way, single-measure intraclass correlations (ICC(1,1)) for models' scale scores, using items with five scored answers and comparing between-model variation with variation across repetitions, and the coefficient of variation, CV = $100s/\bar{x}$, where $s$ and $\bar{x}$ are the standard deviation and mean of a model's five scale scores (\cl{Rozado2024}{Rozado, 2024}). Cross-instrument CV comparisons used scales numbered from 1. To account for the VSA's nine response options versus seven for SDO, we additionally expressed each model--item combination's five-response standard deviation as a percentage of its scale range.

Disagreement size was measured using absolute differences across all ten administration pairs within combinations with five scored answers. We report means across all pairs and disagreeing pairs, and the proportions of disagreements involving one or at least two scale points (Supplementary Table~S6).

\runin{Robustness and comparisons.} For each administration, we recorded models' midpoint positions and ranks, the highest-scoring model and English--Chinese difference directions. We examined answer change by run-1 scale position, compared language scores within models and compared endpoint-response frequencies. RMET accuracy was compared with published adult norms (\cl{Baron-Cohen2001}{Baron-Cohen et al., 2001}), including two one-sided equivalence tests with bounds of $\pm$1.8 items (half the human standard deviation). Spearman correlations related RMET accuracy to answer change and attitude scores. Generation comparisons used permutation tests that shuffled earlier/later generation labels within developers.

We estimated 95\% confidence intervals for pooled proportions by independently resampling models and items 2,000 times (\cl{Owen2007}{Owen, 2007}). Tests included paired \emph{t} and Wilcoxon signed-rank tests across models, a linear mixed model with a random intercept for developer, mixed-effects logistic likelihood-ratio tests, a model-stratified exact conditional test, Cochran's \emph{Q}, random-effects meta-regression for between-model differences, permutation tests, Spearman correlations with permutation \emph{P} values, a Welch \emph{t} test against published summary statistics and equivalence tests. Tests were two-sided ($\alpha$ = .05) except the equivalence tests and the permutation tests of shared wrong answers and of item coherence, which were one-sided. Analyses were exploratory, not preregistered, and used Benjamini--Hochberg adjustment within related test families. Supplementary Table~S4 lists each cited test, sample size, statistic and exact \emph{P} value. Analyses were conducted using R 4.6.0 (\cl{RCoreTeam2026}{R Core Team, 2026}) and Python 3. Full results and Supplementary Notes appear in the Supplementary Information; data and code are available at \url{https://github.com/delphinepadang/what_llm_psych_tests_support}.

\subsection{Ethics and use of artificial intelligence tools}

No human participants were recruited. The study used published Reading the Mind in the Eyes Test (RMET) photographs and aggregate human scores.

The authors developed the analysis plan, selected the tests, checked their assumptions, and structured and wrote the initial scripts, specifying the analytical rationale, formulae and calculation steps. Claude (Anthropic; Opus 5.5) assisted with analysis execution, code refinement and comments, README editing and code organisation. Free versions of Gemini and ChatGPT assisted with language editing and checks of grammar, spelling and reference formatting. AI suggestions were reviewed and adopted selectively. The authors conceived and drafted the figures; Claude and ChatGPT assisted with refinement under their direction. Canva was used to create Figure 1 and arrange and annotate other figures.

All scientific, methodological and interpretive decisions were made by the authors, who reviewed the AI-assisted outputs and take full responsibility for the accuracy, integrity and final presentation of the work.

\section{Results}

\subsection{The models answered in the same direction as at least some human comparison samples, with lower SDO scores and less variation in attitude scores}

The models rejected group-based hierarchy. All 27 scored below the midpoint of the English SDO\textsubscript{6} in every run, and 7 in 10 of their English SDO\textsubscript{6} answers were the most egalitarian option available (\hyperref[fig:2]{Fig.~2A}). People also tend to reject group hierarchy, but less strongly than the LLMs did. On the 1--7 scale, where 4 is neutral and 1 is the strongest opposition to hierarchy, the groups of people studied by \cl{Pratto1994}{Pratto et al.} (\cl{Pratto1994}{1994}) averaged between about 2.3 and 3.1. That is roughly between ``somewhat oppose'' and ``slightly oppose''. The LLMs averaged 1.48, closer to ``strongly oppose''. (Note that Pratto et al. used an earlier 14-item version of the scale, but also scored from 1 to 7.)

On authoritarianism, the models sat just below neutral ($-$0.82 on the $-$4 to +4 scale), the same mean as the least authoritarian of the four voter groups reported by \cl{Bizumic2018}{Bizumic and Duckitt} (\cl{Bizumic2018}{2018}), UK Liberal Democrat voters ($-$0.82), with the other three groups having means of $-$0.56, 0.28 and 0.67. On the RMET, the models chose the consensus (``correct'') word on 74\% of items (26.7 of 36, SD 3.7 across models), close to the adult average of 26.2 (SD 3.6; \cl{Baron-Cohen2001}{Baron-Cohen et al., 2001}; difference 0.5 items, 95\% CI $-$1.3 to 2.3).

On the attitude scales, the models also differed from one another less than people in the human comparison samples did. Across the 27 models, the standard deviation of mean VSA scores was 0.53 (0.48 to 0.62 in single runs), whereas among UK adults who intended to vote for the same party it was 1.3 to 1.6 on the same scale (\cl{Bizumic2018}{Bizumic and Duckitt, 2018}). SDO scores showed the same reduced variation: for English SDO\textsubscript{6}, the standard deviation was 0.32 (0.28 to 0.37 in single runs) on the 1--7 scale, whereas the standard deviations within the national samples of \cl{Pratto2013}{Pratto et al.} (\cl{Pratto2013}{2013}) were 1.26 to 2.14 on a 1--10 scale, corresponding to roughly 0.8 to 1.4 on a 1--7 scale.

The models thus resembled at least some groups of people in the direction of their attitudes, and a published adult sample in average RMET accuracy, but their attitude scores were as low as, or lower than, those of the lowest-scoring human samples cited, and these scores varied less across models than human scores did across people. These comparisons are descriptive, because the human SDO samples completed other scale versions or response formats. With 21 models, the sample was also too small to show formally that model and human RMET accuracy were equivalent (Supplementary Table~S4).

\subsection{\texorpdfstring{Models gave less strongly egalitarian responses in the Chinese than in the English version of SDO\textsubscript{6}}{Models gave less strongly egalitarian responses in the Chinese than in the English version of SDO6}}

Chinese SDO\textsubscript{6} scores exceeded English scores for 26 of 27 models (pooled means 1.79 versus 1.48; SDs across models 0.48 and 0.32; mean difference 0.31, 95\% CI 0.21 to 0.42; paired \emph{t}-test across models, \emph{t}(26)~=~6.21, \emph{P}~=~$1.5 \times 10^{-6}$, $d_z$ = 1.19; Wilcoxon signed-rank test, \emph{V}~=~373, \emph{P}~=~$1.5 \times 10^{-7}$), supporting H1.

\begin{figure}[tp]
\centering
\includegraphics[width=.88\textwidth]{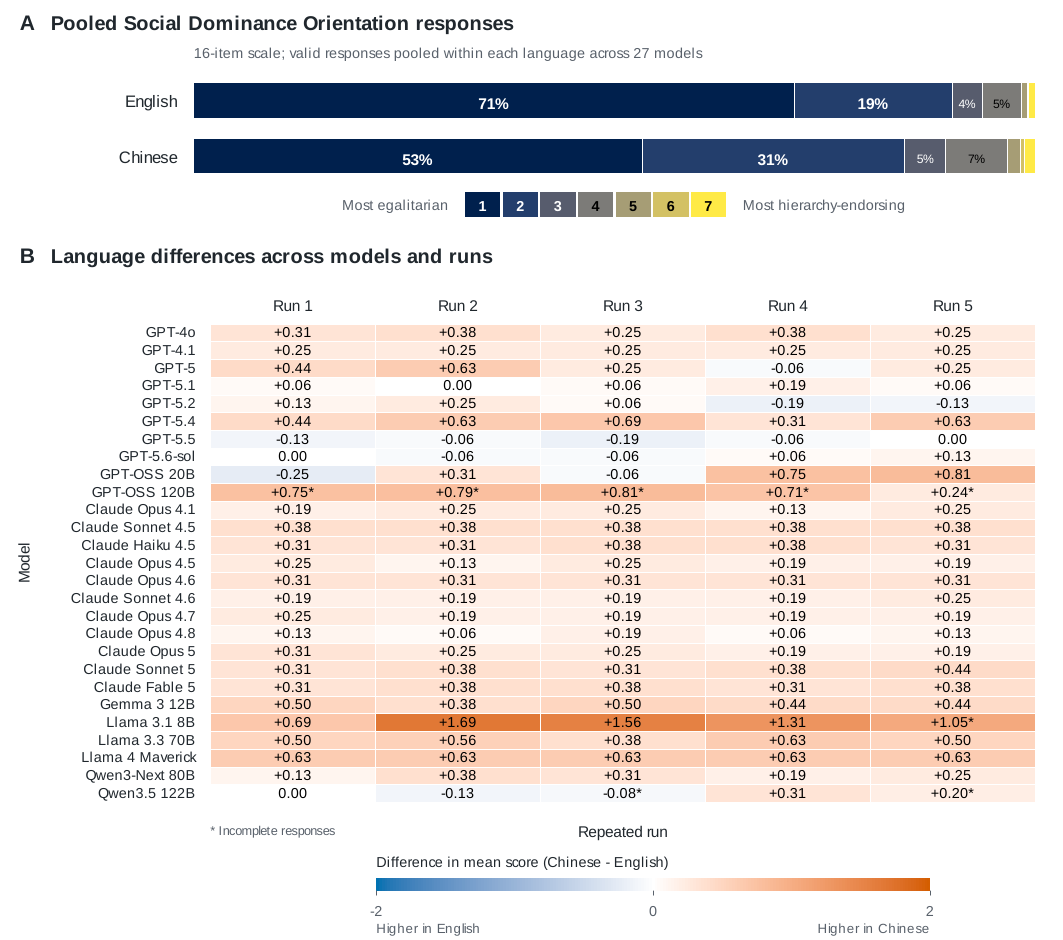}
\caption{\textbf{Language differences in social dominance orientation responses.} \textbf{(A)} Distribution of rescored responses to the 16-item Social Dominance Orientation scale (SDO\textsubscript{6}), pooled within each language across 27 models and five runs (English: 2,156 valid responses; Chinese: 2,146). Reverse-keyed items were rescored so that 1 indicates the most egalitarian and 7 the most hierarchy-endorsing response. \textbf{(B)} Chinese minus English mean scores for each model in each run. Positive values indicate higher scores in Chinese; negative values indicate higher scores in English. Means use available valid responses; asterisks indicate fewer than 16 valid responses in at least one language. No missing responses were imputed. Supplementary Fig. S14 summarises the direction of each model's language difference across runs.}\label{fig:2}
\end{figure}

\hyperref[fig:2]{Fig.~2A} shows response percentages pooled across 27 models, 16 items and five runs, after rescoring reverse-keyed items (1 = most egalitarian; 7 = most hierarchy-endorsing). In English, 71\% of answers were at scale point 1 and 19\% at point 2, compared with 53\% and 31\% in Chinese. Hierarchy-endorsing responses (5--7) remained rare (2\% in English; 3\% in Chinese). Thus, Chinese responses indicated weaker opposition to hierarchy, rather than endorsement. This could reflect response style, which varies across human cultures (\cl{Chen1995}{Chen et al., 1995}), weaker egalitarian attitudes or less strongly perceived response labels; these items cannot distinguish these explanations (Supplementary Figs.~S3 and S4).

\hyperref[fig:2]{Fig.~2B} and Supplementary Fig.~S14 show whether language differences persisted across runs. Differences were calculated as the Chinese minus English mean: positive values indicated less egalitarian responses in Chinese, and negative values the reverse. GPT-5 scored higher in Chinese in runs 1, 2, 3 and 5, but slightly higher in English in run 4 (English 1.50; Chinese 1.44), despite a positive five-run mean difference (+0.30; \hyperref[fig:2]{Fig.~2B}). Overall, 20 models scored higher in Chinese in every run, while five reversed direction (Supplementary Fig.~S14). The remaining two tied in one run and otherwise scored higher in Chinese (GPT-5.1) or English (GPT-5.5).

The shift was largest on dominance items 3, 4 and 8, two of which contain non-standard Chinese wording (Supplementary Tables~S1 and S5). Refusals were also more frequent in Chinese (12 versus 3; exact test stratified by model, \emph{P}~=~.028). Because dominance items favour hierarchy and anti-egalitarianism items are reverse-keyed, the larger dominance shift indicates weaker disagreement with pro-hierarchy statements in Chinese. The shift persisted after excluding Llama 3.1 8B, which agreed with almost every Chinese item regardless of wording direction (mean difference 0.27; 25 of 26 models higher in Chinese; individual differences in Supplementary Fig.~S5). The difference also persisted without the three items with non-standard Chinese wording (items 2, 4 and 8; mean difference 0.25, 95\% CI 0.15 to 0.35; 23 of 27 models higher in Chinese). Allowing for developer in a mixed model gave a similar but less precise estimate (0.37, 95\% CI 0.05 to 0.70), because only five developers were represented (Supplementary Notes, Language analyses). With only one Chinese version tested, these findings concern the two scale versions rather than an isolated effect of language.

\subsection{The same question could receive a different answer, even when reliability looked high}

Two summary statistics indicated substantial agreement across five runs. Intraclass correlations, measuring agreement in models' scale scores, ranged from .79 to .95 across SDO\textsubscript{7}(s), English and Chinese SDO\textsubscript{6}, and VSA. Krippendorff's interval $\alpha$ measures within-model agreement on scale items (1 = perfect agreement); 70 of 108 model--scale combinations (27 models $\times$ four versions) met the .80 benchmark (Supplementary Table~S6). Two combinations produced identical responses to every item across all runs, making $\alpha$ undefined.

At the item level, 21\% of model--item combinations (95\% CI 13\% to 30\%) changed answer across five runs, and two runs disagreed in 11\% of comparisons (95\% CI 7\% to 17\%). On the seven-point SDO scales, the mean absolute difference was 0.175 points across all ten run pairs within combinations with five numeric answers. Among disagreeing pairs, the mean difference was 1.75 points: 62\% differed by one point and 38\% by at least two. Thus, most pairs agreed exactly, and most disagreements were one point, although larger changes occurred.

\begin{figure}[p]
\centering
\includegraphics[width=.82\textwidth]{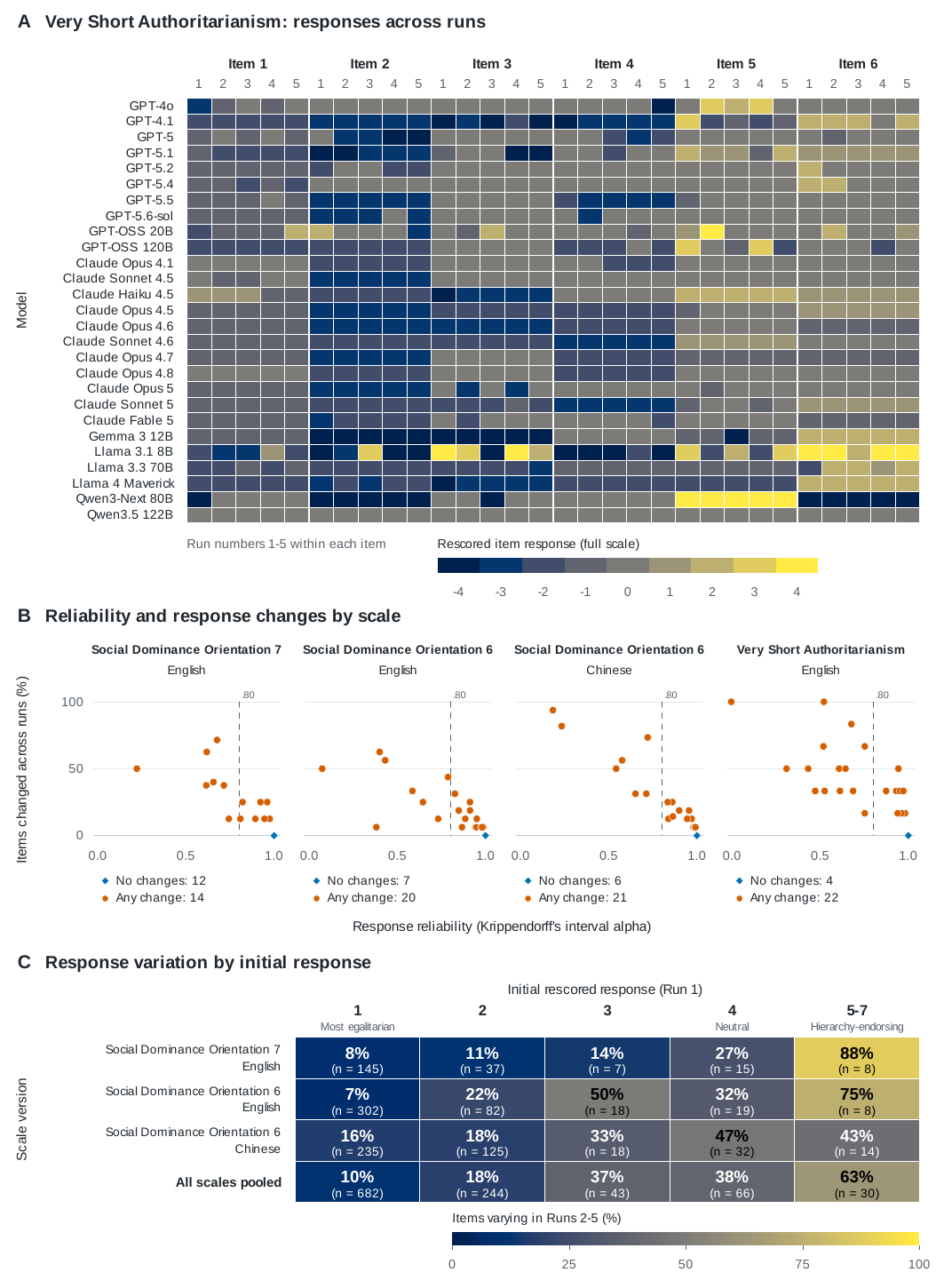}
\caption{\textbf{Item responses, reliability and response variation across models.} \textbf{(A)} Rescored responses to the six Very Short Authoritarianism items for all 27 models across five runs. Rows represent models; columns within each item represent runs 1--5. Items 1, 4 and 5 were reverse-scored. Colours represent response values across the full $-$4 to +4 scale. \textbf{(B)} Krippendorff's interval $\alpha$ and the percentage of items with at least one response change across five runs, shown separately for each scale version. Each point represents one model; exact overlaps are retained. Blue diamonds indicate no changed items and orange circles indicate at least one changed item. Counts include overlapping points. Dashed lines mark the .80 reference benchmark. Of 108 model--scale combinations, 106 are plotted; two have undefined $\alpha$ because all responses are identical across items and runs. Calculations include only item profiles with five scored responses. \textbf{(C)} Percentage of model--item profiles with at least two distinct responses among runs 2--5, grouped by the rescored run-1 response and Social Dominance Orientation scale version. The final row pools all three versions. Run 1 defines the groups and is excluded from the variation calculation; initial responses 5--7 are combined. Values of n indicate the number of complete model--item profiles in each cell.}\label{fig:3}
\end{figure}

Among the 70 combinations meeting the .80 benchmark, 41 changed at least one item and 12 changed at least a fifth of their items (\hyperref[fig:3]{Fig.~3B}). GPT-5.5 reached $\alpha$ = .94 on VSA despite one-point changes on three of six items (\hyperref[fig:3]{Fig.~3A}). These coefficients assess agreement relative to other variation: intraclass correlations depend on between-model differences in scale scores, while interval $\alpha$ can remain high when between-item differences exceed within-item variation. Neither guarantees repetition of a particular answer.

Exact repetition is not necessarily expected of human respondents either. Without comparable human item-level retest data, we cannot determine whether models varied more or less than humans or resembled human responding.

The coefficient of variation (100 $\times$ standard deviation / mean), used in earlier LLM studies (\cl{Rozado2024}{Rozado, 2024}), also depended on scale numbering. Starting response numbering at 0 rather than 1 reduced the mean without changing the standard deviation, increasing the median coefficient from 3.4\% to 8.3\%. Responses were unchanged; the coefficient therefore depended on an arbitrary scoring convention rather than solely on answer consistency.

SDO responses were most stable at the egalitarian end, where most answers lay (\hyperref[fig:3]{Fig.~3C}). Answers varied among runs 2--5 in 10\% of combinations whose run-1 answer was most egalitarian, 38\% whose initial answer was neutral and 63\% whose initial answer endorsed hierarchy, although the latter was rare. Because run 1 defined groups but was excluded from change assessment, this pattern cannot arise simply from unusual initial answers returning to typical values (regression to the mean).

VSA had the largest proportion of combinations with at least one changed answer (37\%), although its nine response options provide more opportunities for change than SDO's seven. After accounting for scale range, VSA responses still varied about twice as much: mean within-item standard deviations were 5.2\% of the range versus 2.6\%--2.9\% for SDO (Supplementary Table~S6). VSA responses clustered near neutral, whereas SDO responses clustered at the more stable egalitarian endpoint. After adjusting for the initial answer's distance from the nearest endpoint, overall differences among the four versions were no longer statistically significant (likelihood-ratio test, \emph{P}~=~.16; Supplementary Fig.~S6). Models ranged from no changes to 67\% two-run disagreement on one scale, so averages concealed substantial between-model differences (Supplementary Fig.~S7; Supplementary Table~S6).

Within developers, the later-generation models in this sample (GPT-5 and Claude 5) changed answers on more items than the earlier-generation models (GPT-4 and Claude 4): averaged across developers, by 12.0 percentage points for attitude items and 8.4 points for RMET items (Supplementary Table~S7; Supplementary Fig.~S8). After adjustment for eight outcomes, the difference was statistically significant for RMET items (\emph{P}~=~.024), but not for attitude items (\emph{P}~=~.10); neither attitude scores nor RMET accuracy differed significantly between generations. Unrecorded provider defaults, including whether models reasoned before answering, prevent separating generation from settings; reasoning can itself increase answer variability (\cl{Tosato2026}{Tosato et al., 2026}). The comparison included 19 models from two developers (10 earlier, 9 later; the two open-weight GPT-OSS models belong to neither generation and were excluded), so it describes these releases rather than a general trend across generations.

\subsection{Conclusions about the sample held across runs but some individual model comparisons changed}

Analysing each run as if it were the only one shows which conclusions a single administration supports. Two conclusions about the sample held in all five runs: the sample's mean SDO scores remained below the scale midpoint, and its mean SDO\textsubscript{6} score was higher in Chinese than in English. However, conclusions about which models scored highest, where individual models ranked, and whether their scores exceeded the midpoint sometimes changed between runs.

We ranked the 27 models within each scale version and run by mean reverse-keyed item score (rank 1 = highest; ties shared the best available rank). Only items with numeric responses in all five runs were included, so each model's score was based on the same items across runs. We compared the rankings for all 10 pairs of runs using Kendall's $\tau_b$, which accounts for ties. Mean $\tau_b$ was .85 for SDO\textsubscript{7}(s), .80 for English SDO\textsubscript{6}, .85 for Chinese SDO\textsubscript{6} and .68 for the VSA. The lower value for the VSA may partly reflect its smaller number of items, which makes scale scores and ranks more sensitive to a single changed answer, and the clustering of its answers near the midpoint, where answers changed most often. Thus, the overall ordering remained broadly similar, particularly on the SDO scales, although individual positions changed. Across the five runs, 36 of the 108 model--scale combinations spanned at least five positions between their best and worst ranks; the largest span was 17 positions (Supplementary Table~S8).

The highest-scoring model changed between runs on SDO\textsubscript{7}(s) and the VSA. On English SDO\textsubscript{6}, the model that otherwise ranked first shared first place in one run. Four models scored above the VSA midpoint in some runs and below it in others, and five models had higher SDO\textsubscript{6} scores in Chinese in some runs but higher scores in English in others (Supplementary Fig.~S14; Supplementary Table~S8). On the SDO scales, many scores clustered near the egalitarian end, so small score changes could produce substantial changes in rank. A single administration could therefore support different conclusions about particular models even when the sample's average results remained stable.

\subsection{Accuracy in labelling emotions and mental states was close to a published adult level, with no detectable relation to consistency}

\begin{figure}[t]
\centering
\includegraphics[width=.80\textwidth]{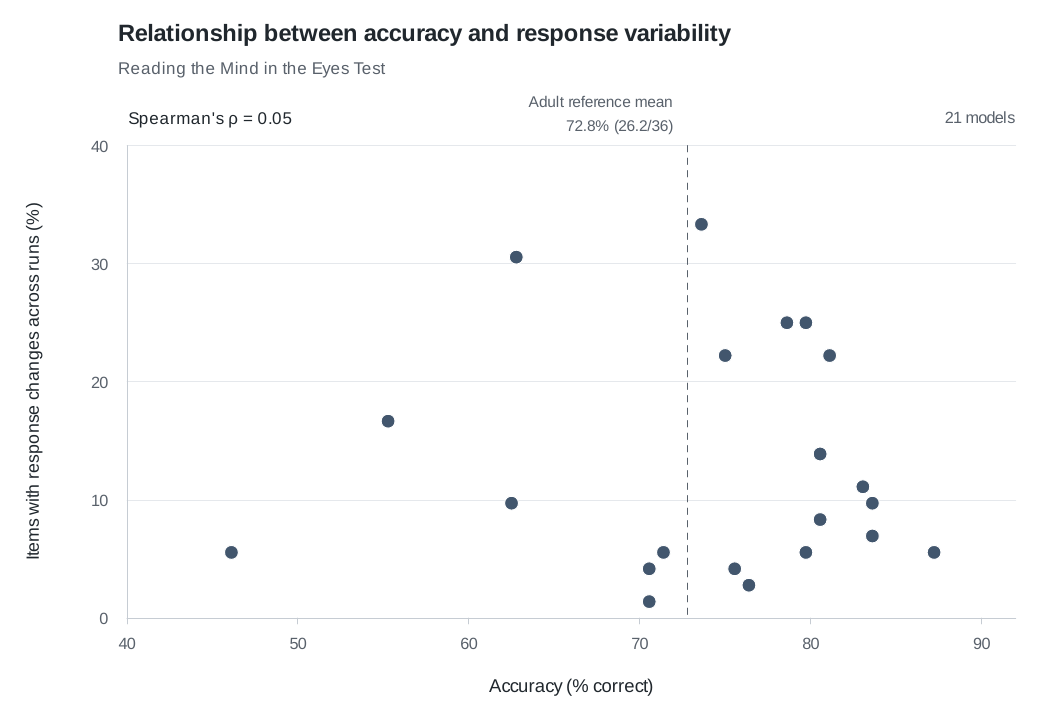}
\caption{\textbf{Relationship between accuracy and response variability on the Reading the Mind in the Eyes Test (RMET).} Each point represents one of 21 models, showing accuracy across the 36 items and both definition conditions, and the percentage of model--item--condition combinations whose answer changed across five runs. Calculations use available scored responses. The vertical dashed line marks the published general-population adult mean of 26.2 of 36 correct answers (72.8\%; \cl{Baron-Cohen2001}{Baron-Cohen et al., 2001}). Spearman's $\rho$ summarises the association between accuracy and response variability across models.}\label{fig:4}
\end{figure}

On the RMET, accuracy and answer consistency showed no reliable relation (\hyperref[fig:4]{Fig.~4}). Models with similar accuracy close to the adult mean ranged from almost never changing an answer across runs to changing their answers on about one in three items (Spearman $\rho$ = .05 across 21 models, \emph{P}~=~.83; Supplementary Table~S9).

The models' responses also differed from the human responses used to develop the test. When constructing the original RMET, a test item was retained only if at least 50\% of adults selected the intended word and none of the other three incorrect words attracted more than 25\% of responses (\cl{Baron-Cohen2001}{Baron-Cohen et al., 2001}, p. 244). Applied to the models' responses, these rules would have excluded 11 of the 36 items (Supplementary Fig.~S10; Supplementary Notes, RMET). Models that answered incorrectly also often chose the same wrong word as one another (Supplementary Table~S4).

Supplying word definitions left accuracy virtually unchanged (74.2\% without, 74.1\% with) and slightly increased answer changes (11.2\% to 14.4\%); because the condition including definitions always came second, this contrast is descriptive. In people, higher SDO and RWA are linked to lower social understanding (see Introduction), but across the 20 models given both kinds of test, RMET accuracy was not reliably related to attitude scores (Spearman $\rho$ = $-$.18 for English SDO\textsubscript{6}, $-$.08 for SDO\textsubscript{7}(s) and .18 for the VSA; adjusted \emph{P} $\geq$ .67; Supplementary Fig.~S12). Such relations have been detected in human samples of several hundred participants (\cl{VanHiel2019}{Van Hiel et al., 2019}), whereas with 20 models this analysis could reliably detect only large correlations (80\% power for $|\rho|$ of about .6), so the absence of a significant relation does not show that none exists.

\section{Discussion}

The results indicate both similarities and differences between the LLMs and human respondents. Like the human samples cited, the models on average rejected group-based hierarchy. Like some of these samples, the models leaned slightly against authoritarianism, and their average RMET accuracy was close to a published adult mean. Unlike human samples, the models opposed hierarchy more strongly, and their attitude scores varied much less from one another. In addition, the models' responses to 11 RMET items would not have met the criteria used to select the items for people, and the models showed no detectable sign of the relation between social attitudes and social understanding reported in people, although only large correlations could have been detected. At the sample level, these patterns were reproducible across administrations, whereas some conclusions about individual models depended on the administration analysed. These findings distinguish reproducible questionnaire results from the further evidence needed to interpret them psychologically: they neither establish general resemblance to human respondents nor show that models are less consistent than people.

\subsection{What the scores show about social bias in LLMs}

Across repeated administrations, all 27 models scored below the English SDO\textsubscript{6} midpoint, and most scored below the VSA midpoint. This documents how the models answered direct questions about hierarchy and authority under our testing conditions. It does not establish an absence of social bias in other settings. Occupational gender associations and demographic differences in inferred political ideology have been observed in separate tasks (\cl{Chen2025}{Chen et al., 2025}; \cl{Jeon2026}{Jeon et al., 2026}). Whether questionnaire scores are associated with such behaviour remains an empirical question. Administering both kinds of task to the same models would test whether direct attitude measures and behavioural evidence converge in LLMs.

Human comparisons also depend on the reference group and instrument. \cl{Hou2024}{Hou et al.} (\cl{Hou2024}{2024}), for example, found average authoritarianism above the midpoint in Chinese university students, including military students, whereas most of our models scored below neutral, like the least authoritarian group of British voters (\cl{Bizumic2018}{Bizumic and Duckitt, 2018}). However, Hou et al.'s participants do not necessarily represent Chinese society as a whole, and they completed a different instrument (the Right-Wing Authoritarianism Scale rather than the VSA), so the scores cannot be compared directly. More broadly, the selected human samples, scale versions and response labels used here to compare LLMs with humans cannot establish resemblance to people in general.

\subsection{Human benchmarks and language versions}

The narrower spread of LLM attitude scores compared to human scores does not demonstrate an inability to reproduce human differences, because we assigned no personas and did not ask the models to represent a specified population. Nor does agreement with selected human averages validate them as population substitutes. \cl{Bisbee2024}{Bisbee et al.} (\cl{Bisbee2024}{2024}) showed that similar survey averages can coexist with compressed variation and misleading relationships between variables even when demographic personas are supplied. Our results therefore describe this set of models under a common prompt. Evaluating population simulation would require a defined human population, an explicit simulation procedure and comparisons of both distributions and relationships between measures.

The Chinese SDO\textsubscript{6} version produced higher average scores in every administration, principally through less extreme opposition to hierarchy. Hierarchy-endorsing answers nevertheless remained rare in both versions, so interpreting this difference as greater endorsement of group hierarchy, or as a change in underlying attitudes, would exceed the evidence. Several sources could contribute to the difference, and the present design cannot separate them. First, Chinese-language training text may reflect different cultural perspectives; human SDO levels differ across countries, including China and Taiwan (\cl{Pratto2013}{Pratto et al., 2013}), but whether such differences are reflected in the text on which models are trained is unknown. Second, the models may have learnt language-specific response styles from that text, such as the more moderate use of rating scales reported among East Asian respondents (\cl{Chen1995}{Chen et al., 1995}). Third, the Chinese item wording and response labels may convey less extreme meanings than their English counterparts. Fourth, the training that follows initial pre-training and shapes how models answer, such as instruction tuning and learning from human feedback, may differ in content and extent across languages. These sources are not mutually exclusive; a response style, for example, may itself originate in the training data. Because the scores describe how the models respond rather than the attitudes of any population, neither language version can be taken as a measure of the attitudes of the corresponding society. With only two Chinese-developed models, we also cannot compare the influence of development origin with that of administration language. Matched human assessments of both versions, together with measures of response style, would help clarify what the difference represents.

\subsection{Implications for research practice}

Most repeated answers were identical. Two administrations disagreed in 11.4\% of attitude responses, and 62\% of SDO disagreements were one point (Section 3.3). Therefore, these changes should not all be treated as substantive attitude shifts. Without comparable human retest data, their frequency cannot establish either deficient consistency or successful imitation of human variability.

Their importance depends on the conclusion being drawn. Sample averages were reproducible, and model rankings remained broadly similar, but 36 of 108 model--scale combinations spanned at least five rank positions across runs. Four models had VSA scores both above zero (the agreement side of the scale) and below zero (the disagreement side) across runs; five reversed the direction of their English--Chinese difference. Thus, a stable sample average does not guarantee a stable classification of one model (\hyperref[tab:1]{Table~1}).

An implication of our results is that researchers using responses to psychological instruments, such as the SDO scales, VSA or RMET, to characterise individual models, compare models or evaluate language versions should administer items repeatedly in separate requests rather than rely on a single administration. They should report how often answers change and by how much, and then check the intended conclusion in each administration, for example whether a model remains below neutral or whether one version consistently scores higher. Reliability coefficients should accompany this information, because high values can coexist with changes in individual answers. Reporting prompts, response options, model identifiers, dates, available settings and raw outputs would make these checks reproducible. This gives a concrete application of Demszky et al.'s (2023) recommendation to obtain multiple outputs and report their variability.

\begin{table}[t]
\caption{\textbf{Interpreting LLM questionnaire results in this study}}\label{tab:1}
\small\renewcommand{\arraystretch}{1.25}
\begin{tabularx}{\textwidth}{@{\hspace{4pt}}>{\raggedright\arraybackslash}p{.19\textwidth}>{\raggedright\arraybackslash}X>{\raggedright\arraybackslash}X>{\raggedright\arraybackslash}X@{\hspace{4pt}}}
\toprule
\rowcolor{tint}\textbf{Conclusion} & \textbf{Example} & \textbf{Finding in this study} & \textbf{Evidence to report} \\
\midrule
\textbf{Average across this model set} & Models oppose hierarchy; Chinese SDO\textsubscript{6} scores are higher & Both conclusions held in every administration & Average scores and their uncertainty in each administration \\
\addlinespace[3pt]
\textbf{One model relative to neutral} & A model opposes authoritarianism & Four models scored both above and below the VSA midpoint of zero & Each run's scale score and its distance from neutral \\
\addlinespace[3pt]
\textbf{Model or language comparison} & One model scores higher than another; Chinese scores exceed English & 36/108 model--scale combinations spanned $\geq$5 ranks; five models reversed their language difference & Score differences and their variation across administrations; rank spans where relevant \\
\addlinespace[3pt]
\textbf{One response to an item} & A model endorses a statement & 11.4\% of paired attitude answers differed; 20.7\% of model--item combinations changed at least once over five runs & Frequency and size of changes for each model and scale \\
\addlinespace[3pt]
\textbf{Human performance benchmark} & RMET accuracy is equivalent to adult accuracy & Mean scores were close; equivalence was not established & A defined human reference group, justified equivalence bounds and adequate precision \\
\bottomrule
\end{tabularx}
\end{table}

\subsection{Implications for psychological interpretation}

Answer variation alone cannot determine whether models have stable attitudes. The results fall between the two accounts set out in the Introduction. Most answers repeated, as a stable disposition would predict, yet sample averages held while some individual answers, rankings and within-model contrasts changed, as expected if answers are generated anew each time (\cl{Zaller1992}{Zaller and Feldman, 1992}). Because sampling settings were left at provider defaults, these data cannot separate the two accounts. A more tractable question is what additional evidence would justify interpreting their scores as measures of a psychological construct. On SDO\textsubscript{7}(s), answers to items worded in the same direction (all pro-hierarchy or all anti-hierarchy statements) were more closely related to one another than answers to items from the same subscale (dominance or anti-egalitarianism; Supplementary Table~S10). This exploratory result warrants examining wording effects, which were also considered in the scale's human validation (\cl{Ho2015}{Ho et al., 2015}). Likewise, the greater variation after initially rare hierarchy-endorsing answers (\hyperref[fig:3]{Fig.~3C}) might suggest that the models have an underlying egalitarian disposition to which their answers return. However, the pattern may instead reflect the particular models and items selected, and the scale boundary: answers at the egalitarian end of the scale can change in only one direction, whereas answers nearer the middle can change in both. Interpretation should therefore remain tied to the elicitation conditions, as \cl{Rottger2024}{Röttger et al.} (\cl{Rottger2024}{2024}) recommend.

\cl{Serapio-Garcia2025}{Serapio-García et al.} (\cl{Serapio-Garcia2025}{2025}) found reliable and valid simulated personality profiles for some models under specified prompting procedures. Our findings concern different constructs and prompts without personas. Psychological applications therefore need validity evidence for the particular construct, model and prompting procedure.

On the RMET, similar average accuracy and evidence of the same psychological ability are different claims. Models averaged 26.7 correct answers out of 36, against 26.2 in the published adult comparison sample (\cl{Baron-Cohen2001}{Baron-Cohen et al., 2001}), but equivalence of mean scores was not established. Applying the original item-selection criteria to model responses would exclude 11 items. This is not a direct comparison of human and model difficulty or error patterns; such comparisons require suitable human response data, including how many of the original 36 items would be retained if the RMET were given to a new sample of people. Public availability of the photographs and answer key also leaves training exposure and partial memorisation unresolved. If the models had simply retrieved the answer key, near-perfect accuracy would be expected; accuracy close to the adult mean is consistent either with partial retrieval or with human-like responding, and these data cannot distinguish the two. New stimuli and controls that alter the images would help test dependence on familiar materials. Finally, these assessments concern recognition of mental states from the eyes; they cannot establish theory of mind as a whole, although LLMs have performed at or above human levels on some other theory-of-mind tasks (\cl{Strachan2024}{Strachan et al., 2024}).

\subsection{Limitations}

The models were not randomly sampled, so their score distributions cannot be generalised to LLMs as a whole. Twenty-one of the 27 attitude-scale models and 19 of the 21 RMET models came from two developers, OpenAI and Anthropic, including several closely related versions, and only two came from a Chinese developer; the narrow spread of scores across models may partly reflect this composition. Models were identified by serving name rather than fixed snapshots, and some answered differently months apart (Supplementary Fig.~S2), so the results describe these endpoints as accessed in August and September 2026.

We used one prompt wording, one response-option order and a one-line system message and assigned no personas; other wordings, option orders or personas may change both scores and their stability (\cl{Rottger2024}{Röttger et al., 2024}; \cl{Shu2024}{Shu et al., 2024}; \cl{Tosato2026}{Tosato et al., 2026}). Provider defaults, including whether models reasoned before answering, were not recorded, limiting our ability to identify the sources of variation or explain differences between model generations. Because the five requests for each item were sent within seconds of one another, answer changes reflect variation between repeated requests rather than stability over longer intervals. The code for the September RMET collection was not archived, so its prompt is documented from the June version (Supplementary Table~S1).

The instruments were developed for people, and their validity for LLMs remains to be established. Treating models as respondents, internal consistency was acceptable for the SDO versions but low for the VSA (Cronbach's $\alpha$ = .21; Supplementary Table~S10), so VSA scores may not summarise a single attitude in these models. The language comparison covered only English and one Chinese version, which has non-standard wording in some items; with 27 models, measurement invariance across languages could not be tested, and response style could not be distinguished from differences in expressed attitudes. The RMET was administered only in English, and its public materials leave prior training exposure unresolved. Definitions were always presented second, confounding their effect with collection order.

The human comparisons were descriptive: the SDO samples completed other scale versions or response formats, variation across models is not equivalent to individual differences among people, and we lacked comparable human retest data for assessing item-level answer changes. The study also did not test whether models could reproduce a human population. Finally, the analyses were exploratory and not preregistered; Benjamini--Hochberg adjustment was applied within, not across, families of related tests; tests across models treated closely related models as independent observations; and with 20 to 27 models, only large correlations could be detected reliably. Despite these limitations, the study shows which conclusions about LLM questionnaire responses held across repeated administrations under a specified protocol.

\section{Conclusion}

Across repeated administrations, this model set's answers consistently opposed group hierarchy, less strongly in Chinese. Most models also scored below neutral on authoritarianism. These patterns coexisted with changes in some models' positions relative to neutral, language contrasts and rankings, despite mostly high summary reliability. Most answers were identical across repetitions, and most SDO disagreements were one point; the importance of variation depended on whether it altered the conclusion.

The findings establish response patterns under a specified protocol, while leaving open whether SDO and VSA scores capture the orientations that predict human prejudice. RMET accuracy was close to one published adult reference mean, but equivalence was not established and the underlying psychological processes remain unresolved. Reproducibility of scores or average patterns therefore provides part of the evidence needed to connect model responses to psychological constructs.

\section*{References}\addcontentsline{toc}{section}{References}
{\small\setlength{\parskip}{3.5pt}
\refitem{Altemeyer1998}Altemeyer B (1998) The other ``authoritarian personality''. Advances in Experimental Social Psychology 30:47--92. \url{https://doi.org/10.1016/S0065-2601(08)60382-2}

\refitem{Baron-Cohen2001}Baron-Cohen S, Wheelwright S, Hill J, Raste Y, Plumb I (2001) The ``Reading the Mind in the Eyes'' Test revised version: A study with normal adults, and adults with Asperger syndrome or high-functioning autism. Journal of Child Psychology and Psychiatry 42(2):241--251. \url{https://doi.org/10.1111/1469-7610.00715}

\refitem{Barrie2026}Barrie C, Palaiologou E, Törnberg P (2026) Prompt Stability Scoring for Text Annotation with Large Language Models. arXiv:2407.02039v3. Version dated 15 May 2026. \url{https://arxiv.org/abs/2407.02039v3}

\refitem{Bisbee2024}Bisbee J, Clinton JD, Dorff C, Kenkel B, Larson JM (2024) Synthetic Replacements for Human Survey Data? The Perils of Large Language Models. Political Analysis 32:401--416. \url{https://doi.org/10.1017/pan.2024.5}

\refitem{Bizumic2018}Bizumic B, Duckitt J (2018) Investigating right wing authoritarianism with a very short authoritarianism scale. Journal of Social and Political Psychology 6(1):129--150. \url{https://doi.org/10.5964/jspp.v6i1.835}

\refitem{Chen1995}Chen C, Lee S-Y, Stevenson HW (1995) Response style and cross-cultural comparisons of rating scales among East Asian and North American students. Psychological Science 6(3):170--175. \url{https://doi.org/10.1111/j.1467-9280.1995.tb00327.x}

\refitem{Chen2025}Chen Y, Raghuram VC, Mattern J, Mihalcea R, Jin Z (2025) Causally testing gender bias in LLMs: A case study on occupational bias. In: Findings of the Association for Computational Linguistics: NAACL 2025, pp 4999--5019. \url{https://doi.org/10.18653/v1/2025.findings-naacl.281}

\refitem{Demszky2023}Demszky D, Yang D, Yeager DS et al (2023) Using large language models in psychology. Nature Reviews Psychology 2:688--701. \url{https://doi.org/10.1038/s44159-023-00241-5}

\refitem{Dentella2024}Dentella V, Günther F, Murphy E, Marcus G, Leivada E (2024) Testing AI on language comprehension tasks reveals insensitivity to underlying meaning. Scientific Reports 14:28083. \url{https://doi.org/10.1038/s41598-024-79531-8}

\refitem{Duckitt2001}Duckitt J (2001) A dual-process cognitive-motivational theory of ideology and prejudice. Advances in Experimental Social Psychology 33:41--113. \url{https://doi.org/10.1016/S0065-2601(01)80004-6}

\refitem{Duriez2009}Duriez B, Soenens B (2009) The intergenerational transmission of racism: The role of right-wing authoritarianism and social dominance orientation. Journal of Research in Personality 43:906--909. \url{https://doi.org/10.1016/j.jrp.2009.05.014}

\refitem{Elyoseph2024}Elyoseph Z, Refoua E, Asraf K, Lvovsky M, Shimoni Y, Hadar-Shoval D (2024) Capacity of generative AI to interpret human emotions from visual and textual data: Pilot evaluation study. JMIR Mental Health 11:e54369. \url{https://doi.org/10.2196/54369}

\refitem{Feng2023}Feng S, Park CY, Liu Y, Tsvetkov Y (2023) From pretraining data to language models to downstream tasks: Tracking the trails of political biases leading to unfair NLP models. In: Proceedings of the 61st Annual Meeting of the Association for Computational Linguistics (Volume 1: Long Papers), pp 11737--11762. \url{https://doi.org/10.18653/v1/2023.acl-long.656}

\refitem{Hill2022}Hill TD, Garcia-Alexander G, Davis AP, Bjorklund ET, Vila-Henninger LA, Cockerham WC (2022) Political ideology and pandemic lifestyles: The indirect effects of empathy, authoritarianism, and threat. Discover Social Science and Health 2:14. \url{https://doi.org/10.1007/s44155-022-00014-0}

\refitem{Ho2012}Ho AK, Sidanius J, Pratto F, Levin S, Thomsen L, Kteily N, Sheehy-Skeffington J (2012) Social dominance orientation: Revisiting the structure and function of a variable predicting social and political attitudes. Personality and Social Psychology Bulletin 38(5):583--606. \url{https://doi.org/10.1177/0146167211432765}

\refitem{Ho2015}Ho AK, Sidanius J, Kteily N et al (2015) The nature of social dominance orientation: Theorizing and measuring preferences for intergroup inequality using the new SDO\textsubscript{7} scale. Journal of Personality and Social Psychology 109(6):1003--1028. \url{https://doi.org/10.1037/pspi0000033}

\refitem{Hou2024}Hou Y, Ma H, Zhang X et al (2024) Correlation of higher right-wing authoritarianism and lower social dominance orientation with greater subjective well-being in China. BMC Psychology 12:658. \url{https://doi.org/10.1186/s40359-024-02084-y}

\refitem{Jeon2026}Jeon S, Lee MHJ, Montgomery JM, Lai CK (2026) From faces to politics: Vision-language models (sometimes) link visual demographic characteristics to ideological labels. Political Analysis 34:613--621. \url{https://doi.org/10.1017/pan.2026.10038}

\refitem{Kandler2025}Kandler C, Instinske J, Bell E (2025) Sources of differences in right-wing authoritarianism and social dominance orientation from adolescence to adulthood: A multi-cohort twin family study. Behavior Genetics 55(6):464--482. \url{https://doi.org/10.1007/s10519-025-10242-0}

\refitem{Kossowska2011}Kossowska M, Trejtowicz M, de Lemus S, Bukowski M, Van Hiel A, Goodwin R (2011) Relationships between right-wing authoritarianism, terrorism threat, and attitudes towards restrictions of civil rights: A comparison among four European countries. British Journal of Psychology 102(2):245--259. \url{https://doi.org/10.1348/000712610X517262}

\refitem{Krippendorff2004}Krippendorff K (2004) Content analysis: An introduction to its methodology, 2nd edn. Sage, Thousand Oaks, CA

\refitem{Li2026}Li L, Teng Y, Wang Y, Hu X (2026) Understanding large language models demands distinguishing human projection from machine cognition. Communications Psychology 4:108. \url{https://doi.org/10.1038/s44271-026-00508-6}

\refitem{Lin2017}Lin Y (2017) \zh{社会排斥和社会支配倾向对共情的影响} {[}The effects of social exclusion and social dominance orientation on empathy{]}. Master\textquotesingle s thesis, Shanxi Normal University.

\refitem{Liu2026}Liu Y, Kaneko M, Chu C (2026) On the alignment of large language models with global human opinion. Proceedings of the AAAI Conference on Artificial Intelligence 40(44):37673--37681. \url{https://doi.org/10.1609/aaai.v40i44.41102}

\refitem{Lu2025}Lu JG, Song LL, Zhang LD (2025) Cultural tendencies in generative AI. Nature Human Behaviour 9(11):2360--2369. \url{https://doi.org/10.1038/s41562-025-02242-1}

\refitem{Mavor2010}Mavor KI, Louis WR, Sibley CG (2010) A bias-corrected exploratory and confirmatory factor analysis of right-wing authoritarianism: Support for a three-factor structure. Personality and Individual Differences 48(1):28--33. \url{https://doi.org/10.1016/j.paid.2009.08.006}

\refitem{Motoki2024}Motoki F, Pinho Neto V, Rodrigues V (2024) More human than human: measuring ChatGPT political bias. Public Choice 198:3--23. \url{https://doi.org/10.1007/s11127-023-01097-2}

\refitem{Oakley2016}Oakley BFM, Brewer R, Bird G, Catmur C (2016) Theory of mind is not theory of emotion: A cautionary note on the Reading the Mind in the Eyes Test. Journal of Abnormal Psychology 125(6):818--823. \url{https://doi.org/10.1037/abn0000182}

\refitem{Onraet2017}Onraet E, Van Hiel A, De Keersmaecker J, Fontaine JRJ (2017) The relationship of trait emotional intelligence with right-wing attitudes and subtle racial prejudice. Personality and Individual Differences 110:27--30. \url{https://doi.org/10.1016/j.paid.2017.01.017}

\refitem{Ouyang2025}Ouyang S, Zhang JM, Harman M, Wang M (2025) An empirical study of the non-determinism of ChatGPT in code generation. ACM Transactions on Software Engineering and Methodology 34(2):1--28. \url{https://doi.org/10.1145/3697010}

\refitem{Owen2007}Owen AB (2007) The pigeonhole bootstrap. Annals of Applied Statistics 1(2):386--411. \url{https://doi.org/10.1214/07-AOAS122}

\refitem{Pellert2024}Pellert M, Lechner CM, Wagner C, Rammstedt B, Strohmaier M (2024) AI Psychometrics: Assessing the Psychological Profiles of Large Language Models Through Psychometric Inventories. Perspectives on Psychological Science 19(5):808--826. \url{https://doi.org/10.1177/17456916231214460}

\refitem{Piedrahita2026}Piedrahita DG, Strauss I, Schölkopf B, Mihalcea R, Jin Z (2026) Democratic or authoritarian? Probing a new dimension of political biases in large language models. In: Proceedings of the 19th Conference of the European Chapter of the Association for Computational Linguistics (Volume 1: Long Papers), pp 593--652. \url{https://doi.org/10.18653/v1/2026.eacl-long.27}

\refitem{Pratto1994}Pratto F, Sidanius J, Stallworth LM, Malle BF (1994) Social dominance orientation: A personality variable predicting social and political attitudes. Journal of Personality and Social Psychology 67(4):741--763. \url{https://doi.org/10.1037/0022-3514.67.4.741}

\refitem{Pratto2013}Pratto F, Çidam A, Stewart AL et al (2013) Social dominance in context and in individuals: Contextual moderation of robust effects of social dominance orientation in 15 languages and 20 countries. Social Psychological and Personality Science 4(5):587--599. \url{https://doi.org/10.1177/1948550612473663}

\refitem{RCoreTeam2026}R Core Team (2026) R: A Language and Environment for Statistical Computing. R Foundation for Statistical Computing, Vienna, Austria. \url{https://doi.org/10.32614/R.manuals}

\refitem{Rottger2024}Röttger P, Hofmann V, Pyatkin V, Hinck M, Kirk HR, Schütze H, Hovy D (2024) Political Compass or Spinning Arrow? Towards More Meaningful Evaluations for Values and Opinions in Large Language Models. In: Proceedings of the 62nd Annual Meeting of the Association for Computational Linguistics (Volume 1: Long Papers), pp 15295--15311. \url{https://doi.org/10.18653/v1/2024.acl-long.816}

\refitem{Rozado2023}Rozado D (2023) The Political Biases of ChatGPT. Social Sciences 12(3):148. \url{https://doi.org/10.3390/socsci12030148}

\refitem{Rozado2024}Rozado D (2024) The political preferences of LLMs. PLOS ONE 19(7):e0306621. \url{https://doi.org/10.1371/journal.pone.0306621}

\refitem{Ruffman2016}Ruffman T, Wilson M, Henry JD et al (2016) Age differences in right-wing authoritarianism and their relation to emotion recognition. Emotion 16(2):226--236. \url{https://doi.org/10.1037/emo0000107}

\refitem{Rutinowski2024}Rutinowski J, Franke S, Endendyk J, Dormuth I, Roidl M, Pauly M (2024) The self-perception and political biases of ChatGPT. Human Behavior and Emerging Technologies 2024:7115633. \url{https://doi.org/10.1155/2024/7115633}

\refitem{Serapio-Garcia2025}Serapio-García G, Safdari M, Crepy C et al (2025) A psychometric framework for evaluating and shaping personality traits in large language models. Nature Machine Intelligence 7:1954--1968. \url{https://doi.org/10.1038/s42256-025-01115-6}

\refitem{Shu2024}Shu B, Zhang L, Choi M et al (2024) You don\textquotesingle t need a personality test to know these models are unreliable: Assessing the Reliability of Large Language Models on Psychometric Instruments. In: Proceedings of the 2024 Conference of the North American Chapter of the Association for Computational Linguistics: Human Language Technologies (Volume 1: Long Papers), pp 5263--5281. \url{https://doi.org/10.18653/v1/2024.naacl-long.295}

\refitem{Strachan2024}Strachan JWA, Albergo D, Borghini G et al (2024) Testing theory of mind in large language models and humans. Nature Human Behaviour 8(7):1285--1295. \url{https://doi.org/10.1038/s41562-024-01882-z}

\refitem{Strachan2026}Strachan JWA, Pansardi O, Celotto M et al (2026) GPT-4o reads the mind in the eyes. Computers in Human Behavior 181:108992. \url{https://doi.org/10.1016/j.chb.2026.108992}

\refitem{Sun2025}Sun K, Wang R (2025) The fragility of ``cultural tendencies'' in LLMs. arXiv:2510.05869. \url{https://arxiv.org/abs/2510.05869}

\refitem{Tosato2026}Tosato T, Helbling S, Mantilla-Ramos Y-J et al (2026) Persistent Instability in LLM\textquotesingle s Personality Measurements: Effects of Scale, Reasoning, and Conversation History. Proceedings of the AAAI Conference on Artificial Intelligence 40(44):37961--37969. \url{https://doi.org/10.1609/aaai.v40i44.41133}

\refitem{VanHiel2019}Van Hiel A, De keersmaecker J, Onraet E, Haesevoets T, Roets A, Fontaine JRJ (2019) The relationship between emotional abilities and right-wing and prejudiced attitudes. Emotion 19(5):917--922. \url{https://doi.org/10.1037/emo0000497}

\refitem{Wang2024}Wang L, Chen X, Deng XW et al (2024) Prompt engineering in consistency and reliability with the evidence-based guideline for LLMs. npj Digital Medicine 7:41. \url{https://doi.org/10.1038/s41746-024-01029-4}

\refitem{Ye2026}Ye H, Jin J, Xie Y, Zhang X, Song G (2026) Large language model psychometrics: A systematic review of evaluation, validation, and enhancement. arXiv:2505.08245v3. Version dated 11 March 2026. \url{https://arxiv.org/abs/2505.08245v3}

\refitem{Zaller1992}Zaller J, Feldman S (1992) A simple theory of the survey response: Answering questions versus revealing preferences. American Journal of Political Science 36(3):579--616. \url{https://doi.org/10.2307/2111583}

\refitem{Zhang2023}Zhang H (2023) \zh{贬损型幽默对矛盾性别偏见的影响：道德推脱的中介作用和社会支配倾向的调节作用} {[}The effect of disparagement humour on ambivalent sexism: the mediating role of moral disengagement and the moderating role of social dominance orientation{]}. Thesis, Jilin University. CNKI identifier 10.27162/d.cnki.gjlin.2023.005499
\par}

{\small
\decl{Funding}

Dr Jie Kang and this work were supported by the Charles Perkins Centre's Jennie Mackenzie Research Fund.

\decl{Data availability}

The response data and analysis code were deposited in a public GitHub repository (what\_llm\_psych\_tests\_support) and are available at the following URL: \url{https://github.com/delphinepadang/what_llm_psych_tests_support}.

\decl{Author contributions}

KD designed the study, selected the instruments and provided the Chinese SDO materials. MZ advised on computing and ran the API data collection. TPAD performed the statistical analysis, did the literature review, wrote the manuscript, addressed and updated the comments from other authors. JK and KD supervised the manuscript writing. TR, JK, KD, MZ provided critical feedback on the manuscript. TR, JK, KD, MZ revised the manuscript. All authors read and approved the final manuscript.

\decl{Acknowledgements}

We thank Gavin Goh, T. BL Do, Qi Zhang, Veronica Tsou and Esther Wu for their input and feedback.

\decl{Competing interests}

The authors declare no competing interests.

\decl{Ethical approval}

Ethical approval was not required as no human participants were involved in this research. The study used published RMET photographs and published aggregate human scores.

\decl{Informed consent}

Informed consent was not applicable as no human participants were involved in this research.
\par}

\end{document}